\documentclass[letterpaper]{article} 
\usepackage{aaai2027}  
\usepackage[hyphens]{url}  
\usepackage{graphicx} 
\usepackage{natbib}  
\usepackage{caption} 
\usepackage{algorithm}
\usepackage{algorithmic}
\usepackage{newfloat}
\usepackage{listings}
\DeclareCaptionStyle{ruled}{labelfont=normalfont,labelsep=colon,strut=off} 
\floatstyle{ruled}
\newfloat{listing}{tb}{lst}{}
\floatname{listing}{Listing}

\usepackage{amsmath}
\usepackage{amssymb}
\usepackage{amsthm}
\usepackage{booktabs}
\usepackage{soul}
\usepackage{makecell}
\usepackage[table]{xcolor}
\usepackage{tcolorbox}
\tcbuselibrary{skins,breakable}
\newtcolorbox{promptbox}[1][]{enhanced,breakable,sharp corners,colback=black!2,colframe=black!45,
  boxrule=0.4pt,toprule=0.8pt,bottomrule=0.8pt,leftrule=0pt,rightrule=0pt,
  left=4pt,right=4pt,top=3pt,bottom=3pt,
  colbacktitle=black!10,coltitle=black,fonttitle=\sffamily\bfseries\small,
  toptitle=2pt,bottomtitle=2pt,titlerule=0.4pt,
  segmentation style={black!35,dashed},
  fontupper=\footnotesize,
  before upper={\parindent=0pt\parskip=2pt},#1}

\usepackage{tabularx}
\usepackage{siunitx}
\usepackage{enumitem}
\usepackage{multirow}
\usepackage{mathtools}
\usepackage{pifont}
\newcommand{\cmark}{\ding{51}}
\newcommand{\xmark}{\ding{55}}
\DeclareUnicodeCharacter{0394}{$\Delta$}
\DeclareUnicodeCharacter{03C4}{$\tau$}

\newtheorem{theorem}{Theorem}

\usepackage{xspace}
\newcommand{\indic}[1]{\mathbf{1}\!\left[#1\right]}
\newcommand{\Model}{ALEX\xspace}
\makeatletter
\newcommand{\ie}{\emph{i.e.}\@ifnextchar.{\!\@gobble}{}}
\newcommand{\eg}{\emph{e.g.}\@ifnextchar.{\!\@gobble}{}}
\newcommand{\etc}{etc\@ifnextchar.{}{.\@}}
\makeatother

\title{ALEX: Adaptive Legal RAG via Complexity-Aware Routing and Coherence-Driven Evidence Optimization}
\author{
    Shiyuan Liu\textsuperscript{\rm 1},
    Ao Sun\textsuperscript{\rm 2},
    Beibei Hu\textsuperscript{\rm 3},
    Xiaoyang Wang\textsuperscript{\rm 4}\corresponding,
    Ying Zhang\textsuperscript{\rm 5}\corresponding
}
\affiliations{
    \textsuperscript{\rm 1}Australian Artificial Intelligence Institute, University of Technology Sydney\\
    \textsuperscript{\rm 2}School of Computer Science and Technology, Zhejiang Gongshang University\\
    \textsuperscript{\rm 3}College of Textile and Fashion, Hunan Institute of Engineering\\
    \textsuperscript{\rm 4}School of Computer Science and Engineering, University of New South Wales\\
    \textsuperscript{\rm 5}Laboratory for Statistical Monitoring and Intelligent Governance of Common Prosperity, Zhejiang Gongshang University\\
    shiyuan.liu-1@student.uts.edu.au, sunaosun47@gmail.com, mindyhbb@gmail.com,
    xiaoyang.wang1@unsw.edu.au, ying.zhang@zjgsu.edu.cn
}

\begin{document}

\maketitle

\begin{abstract}
Legal retrieval-augmented generation (RAG) has become an effective paradigm for answering domain-grounded legal questions. 
However, existing legal RAG systems remain limited in two aspects: (i) reasoning follows a query-agnostic workflow, which results in mismatched reasoning depth and degrades the accuracy--efficiency trade-off; and (ii) retrieval selects top-k passages by query--passage relevance without enforcing set-level coherence, so incoherent evidence can overwhelm and mislead downstream legal reasoning.
To address these limitations, we propose ALEX, an Adaptive Legal EXecutor framework that unifies complexity-aware workflow routing with coherence-driven evidence optimization.
ALEX includes (1) a complexity classifier that assigns questions to three complexity levels via multi-metric assessment and confidence-driven pseudo-labeling, (2) a dynamic routing mechanism that directs queries to specialized reasoning workflows based on predicted complexity, and (3) a coherence-driven evidence optimization module that evaluates set-level quality beyond relevance and transforms fragmented evidence into a structured reasoning chain via targeted supplementation and pruning.
On two legal RAG benchmarks, ALEX outperforms the best baseline by 8.95 and 5.49 percentage points in accuracy and by 8.97 and 7.67 percentage points in weighted F1, respectively.
\end{abstract}

\section{Introduction}
\label{sec:introduction}
Large Language Models (LLMs) have substantially advanced natural language understanding and generation \cite{ouyang2022training,kandpal2023large,liu2026discovering,liu2026hyperjoin,xu2026c}.
To improve factual accuracy in knowledge-intensive domains \cite{zhao2024financemath,tan2026weaving} and limit misinformation \cite{wang2024efficient,wang2026approximating}, retrieval-augmented generation (RAG) \cite{lewis2020retrieval} grounds responses in external knowledge.
Retrieval-grounded pipelines have been applied to knowledge-based visual question answering through search agents \cite{wu2026promsa,chen2026learning} and entity-aligned retrieval \cite{xu2026beyond}, as well as to legal question answering \cite{gao2023retrieval,wiratunga2024cbr}.
However, legal questions vary widely in reasoning demands \cite{steging2025parameterized,chouhan2024lexdrafter,wang2026hse}.
They span simple statutory lookups (e.g., ``In the state of Georgia, are eviction cases first heard in high court?'') and complex scenarios that require multi-layered analysis of precedents, statutes, and jurisdictional nuances \cite{wang2025mars} (e.g., ``Odum owned Brightacre{\ldots} if Farley is living thirty years from the date of this deed, would Farley{\ldots} acquire an interest in the land?'').
Therefore, matching reasoning depth to query complexity is essential for producing accurate, legally grounded answers.

Recent studies have improved legal RAG systems \cite{nigam2025nyayarag,kabir2025legalrag,wiratunga2024cbr,kalra2024hypa} primarily by refining context quality and reasoning structure.
Retrieval-centric methods construct more relevant context through hybrid retrieval \cite{wang2025rag+,park2025lrage}, knowledge-graph integration \cite{barron2025bridging,matsumoto2024kragen,tan2025paths}, or hypergraph-based memory \cite{zai2026trace}.
In parallel, multi-stage pipelines support deeper analysis by decomposing complex legal problems into intermediate steps \cite{nguyen2025ma,zai2026proh}.
Despite these advances, most existing frameworks still follow \textbf{a query-agnostic workflow} that applies a uniform processing strategy regardless of query complexity.
Consequently, this uniform design fails to balance accuracy and efficiency across queries.
Simple queries waste computational resources, whereas complex ones lack the specialized reasoning needed for legally grounded answers.
Even adaptive legal RAG systems adjust retrieval parameters or refine queries at isolated stages \cite{kalra2024hypa,kabir2025legalrag} and leave the overall reasoning workflow fixed.
Moreover, routing legal queries reliably remains difficult because expert-annotated complexity labels are scarce and costly.

Beyond workflow rigidity, a further challenge is the \textbf{lack of set-level coherence} in retrieved evidence.
While prior methods apply reranking or refinement mechanisms \cite{wang2025rag+,kalra2024hypa}, they primarily operate under an item-centric paradigm that treats evidence as a list of independent passages rather than a structured whole.
In the legal domain, where conclusions must be grounded in a coherent chain of authority, such fragmentation can introduce disconnected or contradictory passages that weaken downstream reasoning.
This incoherence can lead to ``patchwork reasoning'' or hallucinated conclusions, even when the underlying language model is strong.

To address these limitations, we propose \textbf{ALEX} (\textbf{A}daptive \textbf{L}egal \textbf{EX}ecutor), which unifies complexity-aware workflow routing with coherence-driven evidence optimization.
In ALEX, the core idea is to (i) assess the inherent reasoning complexity of a query and route it to an appropriate workflow, and (ii) optimize the retrieved evidence set when set-level defects are detected.
Concretely, \Model~consists of three modules.
First, a complexity classifier trained with multi-metric seed assessment and confidence-driven pseudo-labeling assigns each legal question to one of three tiers (Simple, Medium, or Complex) to control reasoning depth.
Second, an adaptive routing mechanism dispatches queries to specialized workflows based on their predicted tier, spanning direct retrieval-augmented generation, iterative refinement, and multi-step chain-of-verification.
Third, for complex queries, a coherence-driven evidence optimization module evaluates set-level coherence and keyword coverage, organizes retrieved passages into a five-layer legal reasoning chain through targeted supplementation, and resolves contradictions by pruning conflicting or redundant items.
Together, these three modules reduce the mismatch between query complexity and reasoning depth while limiting error propagation from fragmented retrieval.
This paper makes the following contributions:

\begin{itemize}[leftmargin=10pt, topsep=1pt]
\item{} We propose \Model, an adaptive legal RAG framework that unifies complexity-aware workflow routing and coherence-driven evidence optimization.
\item{} We develop a legal question complexity classifier trained via multi-metric seed construction and confidence-driven pseudo-labeling, together with three specialized workflows that match reasoning depth to predicted complexity.
\item{} We introduce a coherence-driven evidence optimization module that diagnoses defective evidence sets and structures them into a five-layer legal reasoning chain.
\item{} We derive two theoretical upper bounds that quantify how routing errors and set-level evidence quality constrain end-to-end accuracy.
\end{itemize}

\section{Related Work}
\label{sec:related}
\noindent\textbf{Legal and Structured Retrieval.}
Recent legal RAG systems improve generation reliability through enhanced retrieval and structured knowledge integration.
NyayaRAG separates statutes from precedents to simulate judicial research \cite{nigam2025nyayarag}, LRAGE evaluates retrieval and generation components systematically \cite{park2025lrage}, RAG+ introduces application-aware reasoning \cite{wang2025rag+}, and graph-based retrieval captures hierarchical legal relations \cite{barron2025bridging}.
These methods strengthen legal context construction, but generally prioritize the relevance or organization of individual retrieved items.
Broader research examines long-horizon visual search in multimodal agents \cite{wu2026vissearch}, unsupervised self-evolution of multimodal large language models \cite{yu2026stabilizing}, look-ahead training of LLM agents \cite{fu2026foreact}, retrieval and tuning for self-distillation of multi-turn tool-calling agents \cite{xu2026dart}, knowledge-graph construction \cite{niu2025tree}, graph and hypergraph learning \cite{chen2025stable,li2026fairness,pan2026hitec,xu2026a,li2026anchorguided}, and graph backdoor defense \cite{pan2026universal}.

\noindent\textbf{Adaptive RAG Systems.}
Adaptive systems address a complementary problem: HyPA-RAG dynamically tunes retrieval parameters for legal texts of varying granularity, while LegalRAG combines relevance assessment and query refinement for multilingual regulatory QA \cite{kalra2024hypa,kabir2025legalrag}.
For general QA, Adaptive-RAG trains a complexity classifier to switch among no-, single-, and multi-step retrieval \cite{jeong2024adaptive}, and MBA-RAG uses a multi-armed bandit to select retrieval strategies by question complexity \cite{tang2025mba}.
By contrast, \Model~learns routing from domain-specific legal complexity signals and couples workflow selection with role-guided, set-level evidence completion and conflict resolution.

\section{Methodology}
\label{sec:method}
\begin{figure*}[t]
    \centering
    \includegraphics[width=\linewidth]{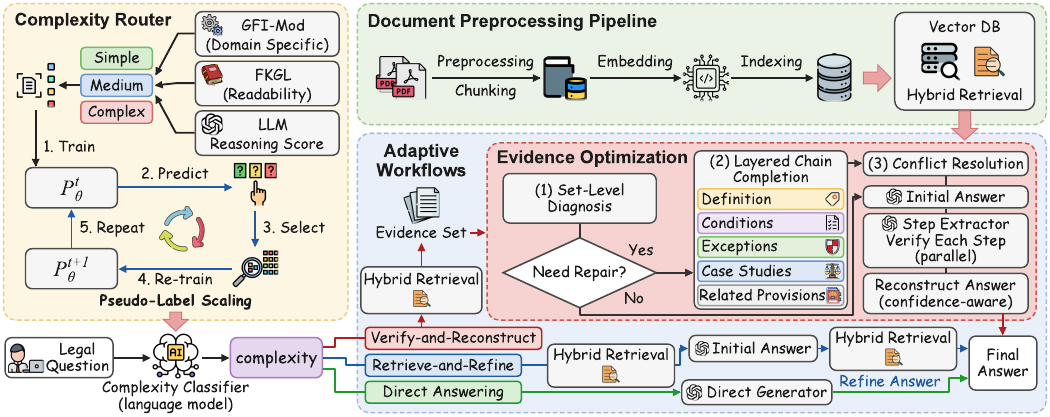}
    \caption{
    Overview of the \Model~framework.
    }
    \label{fig:framework_overview}
\end{figure*}

\subsection{System Overview}

As illustrated in Figure~\ref{fig:framework_overview}, \Model~processes each query through two coupled stages: complexity-aware routing and coherence-driven evidence optimization.
First, a complexity-aware routing mechanism classifies each legal query into one of three complexity levels and dispatches it to a matched workflow with appropriate reasoning depth.
Second, for complex queries where multi-step reasoning is sensitive to retrieval noise, a coherence-driven evidence optimization module diagnoses set-level defects in the retrieved evidence and, when necessary, restructures it into a structured, layered evidence chain before verification.
Together, these two stages avoid unnecessary computation on straightforward queries while strengthening evidence quality and verification reliability on demanding legal questions.

\subsection{Complexity Router}
Our complexity estimation and pseudo-labeling build on our preliminary study \cite{sun2026think}.
Rather than formalizing legal complexity as a complete jurisprudential concept, we operationalize it as the reasoning demand that a legal question imposes on workflow routing.
We estimate this routing-oriented demand using three complementary signals: domain-specific terminology burden, general readability burden, and inferred multi-step reasoning depth.

Training a reliable complexity classifier is difficult because large-scale, expert-annotated datasets in the legal domain are scarce, largely due to the high cost of manual annotation.
To address this scarcity, we adopt a two-step procedure: (1) constructing an initial seed dataset via a multi-metric complexity assessment framework, and (2) iteratively expanding the training set on unlabeled queries through a confidence-driven pseudo-labeling algorithm.

\noindent{\textbf{Seed Signals.}}
To generate initial seed labels for each query~$q$, we quantify the three signals as follows.
The modified Gunning Fog Index \cite{gunning1952technique}, $S_{\mathrm{GFI\text{-}Mod}}(q)$, captures domain-specific terminology burden through sentence length and the density of legal terms identified by an LLM.
The Flesch-Kincaid Grade Level \cite{1975Derivation}, $S_{\mathrm{FKGL}}(q)$, captures general readability burden through average sentence length and syllables per word.
An LLM assigns $S_{\mathrm{LLM}}(q)$ on a 0--10 scale based on logical complexity, depth of legal knowledge, and multi-step reasoning.

We apply min--max normalization to $S_{\mathrm{GFI\text{-}Mod}}$ and $S_{\mathrm{FKGL}}$ to obtain $\hat{S}_{\mathrm{GFI\text{-}Mod}}, \hat{S}_{\mathrm{FKGL}} \in [0,1]$, and fuse the signals into a routing-oriented reasoning-demand score:
\begin{equation}
S_{\mathrm{final}}(q) = w_1 \hat{S}_{\mathrm{GFI\text{-}Mod}}(q) + w_2 \hat{S}_{\mathrm{FKGL}}(q) + w_3 \frac{S_{\mathrm{LLM}}(q)}{10},
\end{equation}
where $w_1$, $w_2$, and $w_3$ weight domain-specific terminology burden, readability burden, and reasoning demand, respectively, with greater weight assigned to the domain-specific and reasoning-based scores.
Using tertile thresholds $Q_1$ and $Q_2$ of the $S_{\mathrm{final}}(q)$ distribution, we assign each seed query~$q$ a label of Simple if $S_{\mathrm{final}}(q) \le Q_1$, Medium if $Q_1 < S_{\mathrm{final}}(q) \le Q_2$, and Complex if $S_{\mathrm{final}}(q) > Q_2$.

\noindent{\textbf{Pseudo-Label Scaling.}}
While the multi-metric framework is effective, its computational and API costs make it infeasible for labeling the entire dataset.
We apply it only to a small portion to create a seed dataset $D_{\text{seed}}$.
We then scale our training set using confidence-driven pseudo-labeling \cite{sohn2020fixmatch}.
A classifier $f_\theta$ trained on $D_{\text{seed}}$ predicts class probabilities on a large unlabeled pool $D_U$.
For each query $u_j \in D_U$, we compute its pseudo-label $\hat{y}_j$ and confidence score $p_j$:
\begin{equation}
\begin{aligned}
    \hat{y}_j &= \arg\max_{c} f_\theta(u_j)_c, \\
    p_j &= \max_{c} f_\theta(u_j)_c.
\end{aligned}
\end{equation}

Predictions with a confidence score $p_{j}$ above a threshold $\tau$ form a pseudo-labeled set:
\begin{equation}
D_{\text{PL}} = \{(u_j, \hat{y}_j) \mid u_j \in D_U \text{ and } p_j > \tau\}.
\label{eq:filtering}
\end{equation}
We then retrain the model on the augmented set $D_{\text{seed}} \cup D_{\text{PL}}$ and repeat this prediction, filtering, and retraining cycle for ten iterations.
This self-training loop improves robustness and accuracy without additional annotation cost.

\subsection{Adaptive Workflows}

After classification, each query is routed to one of three workflows, each tailored to its required analytical depth.
All workflows share a hybrid retriever that combines dense semantic similarity and BM25 scores \cite{mandikal2024sparse}.
It first retrieves a candidate set $D_{\mathrm{cand}}$ by semantic similarity and rescores each $d \in D_{\mathrm{cand}}$ with BM25.
After min--max normalization, the semantic score $S'_{\mathrm{sem}}(d,q)$ and keyword score $S'_{\mathrm{kw}}(d,q)$ are fused as
\begin{equation}
S_{\mathrm{ret}}(d,q) = \alpha S'_{\mathrm{sem}}(d,q) + (1-\alpha) S'_{\mathrm{kw}}(d,q),
\end{equation}
where $\alpha \in [0,1]$ balances semantic relevance and keyword precision; the top-$k$ documents form the initial evidence set $E$.
For complex queries, multi-step reasoning is highly sensitive to retrieval noise; we therefore diagnose $E$ and trigger evidence optimization as needed.

\noindent{\textbf{Direct Answering.}}
This workflow handles straightforward factual questions and aims to produce accurate answers at low computational cost.
A single retrieval call $C_1 = R(q)$ via the shared hybrid retriever $R(\cdot)$ collects the supporting context for generation.
The final answer is then generated via a direct prompt:
\begin{equation}
A_{\text{final}} = \text{LLM}(P_{\text{simple}}(q, C_1)),
\end{equation}
where $P_{\text{simple}}$ is a prompt template designed for direct answer generation from the provided context.
Here, $P_{\text{mode}}$ denotes the prompt template for a given workflow or stage.

\noindent{\textbf{Retrieve-and-Refine.}}
This workflow addresses medium-complexity queries that require deeper analysis and benefit from supplementary evidence.
Specifically, it refines an initial hypothesis by filling knowledge gaps through a two-step process.
First, the system runs an initial retrieval $C_1 = R(q)$ to draft a preliminary answer $A_1$.
In the second step, the system uses $A_1$ to perform a secondary retrieval for additional context:
\begin{equation}
C_2 = R(A_1).
\end{equation}
Finally, the system refines $A_1$ using the retrieved context:
\begin{equation}
A_{\text{final}} = \text{LLM}\big(P_{\text{medium}}(q, A_1, C_2)\big).
\end{equation}

\noindent{\textbf{Verify-and-Reconstruct.}}
This workflow handles complex legal queries that require multi-faceted analysis and verifiable reasoning to mirror the structure of expert legal analysis.
It uses a Chain-of-Verification mechanism \cite{shi2025legalreasoner,xu2024faithful} that decomposes complex reasoning into explicit steps and systematically validates each logical transition.
Before initiating verification, the system retrieves an initial evidence set $E$ via the hybrid retriever and diagnoses its set-level quality; when triggered, the evidence optimization module transforms $E$ into a layered, conflict-resolved evidence chain $E'$ for step-wise verification and answer reconstruction.
We denote the final evidence set as $E^* = E'$ if optimization is triggered, and $E^* = E$ otherwise.
This global evidence set $E^*$ provides the broader legal framework (definitions, statutory requirements, exceptions, precedents, and related provisions), whereas step-specific retrieval during verification supplies targeted evidence for checking individual reasoning steps.
The process begins by generating a preliminary answer and extracting its key reasoning steps:
\begin{equation}
A_1 = \text{LLM}(P_{\text{init}}(q)), \quad Z = \text{StepExtract}(A_1),
\end{equation}
where $Z = \{z_1, z_2, \ldots, z_n\}$ denotes the extracted reasoning steps, and $\text{StepExtract}(\cdot)$ is a prompt-based step extraction operator that decomposes the draft answer into atomic reasoning steps.
The preliminary answer $A_1$ serves solely as a draft hypothesis to propose candidate reasoning paths; it is not used during verification to avoid confirmation bias.
Subsequently, for each step $z_i \in Z$ ($i = 1, \ldots, n$), the system retrieves step-specific evidence and performs verification:
\begin{equation}
\begin{aligned}
C_i &= R(z_i), \\
V_i &= \text{LLM}(P_{\text{verify}}(z_i, q, E^*, C_i)).
\end{aligned}
\end{equation}
Here, $C_i$ is the targeted evidence retrieved before verification, and $V_i$ is the verification result that evaluates step $z_i$ using both $E^*$ and $C_i$.
Each verification result $V_i$ includes a confidence level $\gamma_i \in \{\text{high}, \text{medium},\text{low}\}$ that assesses the reliability of step $z_i$.
Finally, the system reconstructs the answer from $E^*$ and the verification outputs; it retains high-confidence steps and revises low-confidence ones.
Let $V = \{V_i\}_{i=1}^{n}$, $C = \{C_i\}_{i=1}^{n}$, and $\gamma = \{\gamma_i\}_{i=1}^{n}$ denote the complete sets of verification results, retrieved evidence, and confidence levels across all steps:
\begin{equation}
A_{\text{final}} = \text{LLM}(P_{\text{complex}}(q, E^*, Z, V, C, \gamma)).
\end{equation}

Through explicit decomposition, step-wise verification, and reconstruction over $E^*$, this workflow keeps multi-step legal reasoning structured and auditable.

\noindent\textbf{Routing-Error Upper Bound.}
To make the performance bottleneck explicit, we provide a generic upper bound that decouples routing errors from workflow capability.
Let $(q, t) \sim \mathcal{D}$ denote a legal query and its oracle complexity tier $t \in \mathcal{T}=\{\mathrm{S},\mathrm{M},\mathrm{C}\}$ (the target tier used for training and evaluation).
Let the router output a predicted tier $\hat{t}=C(q)$ and deterministically invoke the corresponding workflow $w_{\hat{t}}$ from a fixed set of specialized workflows $\mathcal{W}=\{w_{\mathrm{S}}, w_{\mathrm{M}}, w_{\mathrm{C}}\}$.
Denote by $Y(w,q)\in\{0,1\}$ the correctness indicator of the full end-to-end pipeline when executing workflow $w$ on query $q$ (including retrieval, prompting, and generation).
We define the expected accuracy under a router $C(\cdot)$ as
\begin{equation}
\mathrm{Acc}(C) \triangleq \mathbb{E}_{(q,t)\sim\mathcal{D}}\left[\,\mathbb{E}\big[Y(w_{C(q)}, q)\big]\,\right].
\end{equation}
We also define the \emph{oracle tier routing} accuracy as the performance obtained by perfect routing to the intended tier workflow:
\begin{equation}
\mathrm{Acc}^{\star} \triangleq \mathbb{E}_{(q,t)\sim\mathcal{D}}\left[\,\mathbb{E}\big[Y(w_{t}, q)\big]\,\right].
\end{equation}

All proofs, prompt templates for evidence optimization, and additional experimental results are provided in the online full version~\cite{liu2026alexfull}.

\begin{theorem}[Routing-Error Upper Bound]
\label{thm:routing_ub}
Let $\mathcal{M}=\{C(q)\neq t\}$ be the misrouting event and define
\begin{equation}
\Delta_{\max} \triangleq \sup_{q}\max_{t,t'\in\mathcal{T}}
\left|\mathbb{E}\big[Y(w_t,q)\big]-\mathbb{E}\big[Y(w_{t'},q)\big]\right|.
\end{equation}
Then the gap between learned and oracle tier routing satisfies
\begin{equation}
\left|\mathrm{Acc}^{\star}-\mathrm{Acc}(C)\right|
\le \Pr(\mathcal{M})\cdot \Delta_{\max}
\le \Pr(\mathcal{M}),
\end{equation}
where the last inequality holds because $Y(\cdot,\cdot)\in\{0,1\}$ implies $\Delta_{\max}\le 1$.
\end{theorem}

\newcommand{\routingerrorproof}{%
\begin{proof}
Let $q$ be drawn from the evaluation distribution over queries, and let $t \in \mathcal{T}$ denote its oracle (true) complexity tier. For any tier $t' \in \mathcal{T}$, define the conditional expected correctness of executing the associated workflow $w_{t'}$ on $q$ as
\[
\mu_{t'}(q) \triangleq \mathbb{E}\!\left[Y(w_{t'}, q) \mid q\right] \in [0,1],
\]
where the expectation accounts for any internal randomness of the workflow (e.g., LLM sampling, retrieval stochasticity) given $q$. Note that $\mu_{t'}(q)$ depends only on the chosen workflow $w_{t'}$, not on whether $t'$ matches the true tier $t$.

The oracle-tier accuracy (i.e., the performance when the true tier is known) can be written as
\[
\mathrm{Acc}^\star = \mathbb{E}_{(q,t)}\!\left[\mu_t(q)\right],
\]
while the accuracy under the learned router $C$ is
\[
\mathrm{Acc}(C) = \mathbb{E}_{(q,t)}\!\left[\mu_{C(q)}(q)\right].
\]

Consequently,
\begin{align*}
\mathrm{Acc}^\star - \mathrm{Acc}(C)
&= \mathbb{E}_{(q,t)}\!\left[\mu_t(q) - \mu_{C(q)}(q)\right] \\
&= \mathbb{E}_{(q,t)}\!\left[\bigl(\mu_t(q) - \mu_{C(q)}(q)\bigr)\,\mathbf{1}\{C(q) \neq t\}\right],
\end{align*}
because $\mu_t(q) - \mu_{C(q)}(q) = 0$ whenever $C(q) = t$.

Now fix any $(q,t)$ with $C(q) \neq t$. By definition of $\Delta_{\max}$,
\[
\left|\mu_t(q) - \mu_{C(q)}(q)\right|
\le \max_{t_1,t_2 \in \mathcal{T}} \left|\mu_{t_1}(q) - \mu_{t_2}(q)\right|
\le \Delta_{\max}.
\]

Applying the elementary inequality $|\mathbb{E}[X]| \le \mathbb{E}[|X|]$,
\begin{equation*}
\begin{aligned}
&\left|\mathrm{Acc}^\star - \mathrm{Acc}(C)\right| \\
&\le \mathbb{E}_{(q,t)}\!\Big[
    \left|\mu_t(q) - \mu_{C(q)}(q)\right|
    \mathbf{1}\{C(q)\neq t\}
\Big] \\
&\le \mathbb{E}_{(q,t)}\!\Big[
    \Delta_{\max}\,\mathbf{1}\{C(q)\neq t\}
\Big] \\
&= \Delta_{\max}\,\Pr(\mathcal{M}),
\end{aligned}
\end{equation*}
where $\mathcal{M} = \{C(q) \neq t\}$.

Finally, since $Y(\cdot,\cdot) \in \{0,1\}$, every $\mu_{t'}(q)$ lies in $[0,1]$; hence for all $q$ and any $t_1,t_2 \in \mathcal{T}$,
\[
\left|\mu_{t_1}(q) - \mu_{t_2}(q)\right| \le 1,
\]
which directly implies $\Delta_{\max} \le 1$. Substituting this yields the secondary bound
\[
\left|\mathrm{Acc}^\star - \mathrm{Acc}(C)\right| \le \Pr(\mathcal{M}).
\]
\end{proof}
}

\subsection{Evidence Optimization Module}
\label{sec:repair}

While the hybrid retriever effectively ranks documents by relevance, it does not guarantee set-level coherence or completeness.
Simple queries are answered via a single retrieval-generation pass, and medium queries add one refinement retrieval, whereas complex queries chain multiple verification steps where missing or conflicting support compounds across steps.
To balance repair cost with reasoning need, we apply set-level diagnosis and optimization only within the Complex workflow before step-wise verification and answer reconstruction.

\noindent{\textbf{Set-Level Diagnosis and Triggering.}}
\label{sec:repair_diagnosis}
Given an initial top-$k$ evidence set $E = \{d_1, d_2, \ldots, d_k\}$ retrieved for query $q$, we assess set-level quality using two complementary metrics.
We measure set-level coherence using the average pairwise semantic similarity among document embeddings:
\begin{equation}
\text{coh}(E) = \frac{2}{k(k-1)} \sum_{i=1}^{k-1} \sum_{j=i+1}^{k} \text{sim}(\text{emb}(d_i), \text{emb}(d_j)),
\end{equation}
where $\text{emb}(\cdot)$ is a pre-trained embedding function and $\text{sim}(\cdot, \cdot)$ computes cosine similarity.
A low coherence score reflects topical dispersion and weak semantic concentration within the evidence set. Here, we use ``coherence'' as shorthand for this set-level semantic similarity score; it does not directly measure logical consistency. Explicit contradictions are handled separately in the conflict resolution stage.

We define \textit{coverage} as the proportion of query keywords matched in the evidence set:
\begin{equation}
\text{cov}(q, E) = \frac{1}{|K_q|} \sum_{s \in K_q}\indic{\exists d \in E: \text{match}(s, d)},
\end{equation}
where $K_q$ is the set of query keywords (extracted via TF-IDF and legal term identification, with stopword filtering and normalization), $\indic{\cdot}$ is the indicator function, and $\text{match}(s, d)$ denotes term matching under normalization (handling tokenization, lemmatization, and legal synonym expansion).
Insufficient coverage may indicate that critical legal concepts relevant to the query are absent from the retrieved documents.

The optimization module employs a two-stage gating mechanism to balance sensitivity with computational cost.
First, a threshold-based filter identifies candidate evidence sets: if $\text{coh}(E) < \delta_c \lor \text{cov}(q,E) < \delta_v$, where $\delta_c$ and $\delta_v$ are tunable thresholds, the set enters the candidate pool.
Second, an LLM-based verifier performs binary diagnosis to reduce false positives: $f_{\text{diag}}(q,E) = \text{LLM}(P_{\text{diagnosis}}(q, E)) \in \{0, 1\}$.
We define the triggering function as:
\begin{equation}
\begin{aligned}
g(q,E)=\mathbf{1}\big[\, &
(\text{coh}(E) < \delta_c \ \lor\  \text{cov}(q,E) < \delta_v) \\
& \land\ f_{\text{diag}}(q,E)=1
\,\big].
\end{aligned}
\end{equation}

The optimization is triggered only if $g(q, E) = 1$.
If $f_{\text{diag}}(q,E) = 0$, indicating a false positive from the threshold filter, the original set $E$ is retained; otherwise, the system proceeds to layered chain completion and conflict resolution.

\noindent{\textbf{Layered Chain Completion.}}
\label{sec:repair_layering}
When optimization is triggered ($g(q,E)=1$), we organize $E$ into a five-layer legal reasoning chain in which each layer serves a distinct epistemic function:
(1) \textit{Definition} ($E_{\text{Def}}$): legal term definitions and scope;
(2) \textit{Condition} ($E_{\text{Cond}}$): statutory requirements and constituent elements;
(3) \textit{Exception} ($E_{\text{Excp}}$): exemptions and defenses;
(4) \textit{Case} ($E_{\text{Case}}$): precedent rulings and judicial reasoning;
(5) \textit{Related Provisions} ($E_{\text{Rel}}$): higher-level statutes and foundational principles.
An LLM-based classifier assigns each document $d_i \in E$ to one or more layers in $\mathcal{L} = \{\text{Def}, \text{Cond}, \text{Excp}, \text{Case}, \text{Rel}\}$:
\begin{equation}
L_i = \text{LLM}(P_{\text{classify}}(q, d_i)) \subseteq \mathcal{L},
\end{equation}
In practice, a single prompt call classifies all documents in $E$ and returns a strict JSON object mapping each layer to document indices.
We allow multi-label assignment to capture evidence serving multiple epistemic roles.
The layered structure is then constructed by grouping documents: $E_\ell = \{d_i \in E \mid \ell \in L_i\}$ for each layer $\ell \in \mathcal{L}$.

After initial classification, we identify layers with insufficient coverage.
Let $\mathcal{L}(q) \subseteq \mathcal{L}$ denote the set of layers required by query $q$ (determined heuristically or via LLM; not all queries require all five layers).
For each layer $\ell \in \mathcal{L}(q)$ with $|E_\ell| = 0$, we generate a layer-specific query $q_\ell$ by conditioning on both the original query $q$ and the epistemic function of layer $\ell$ (e.g., retrieving definitions, statutory conditions, or precedent cases).
We perform supplementary retrieval $\tilde{E}_\ell = R(q_\ell)$, classify the newly retrieved documents, and merge them into the corresponding layers.
The iterative completion process terminates when either (i) all required layers satisfy $|E_\ell| \geq 1$ for $\ell \in \mathcal{L}(q)$, or (ii) it reaches a maximum of $r$ iterations, which bounds retrieval cost while promoting layer completeness.

\noindent{\textbf{Conflict Resolution.}}
\label{sec:repair_pruning}
After chain completion, let $E_{\text{layers}} = \{E_\ell\}_{\ell \in \mathcal{L}}$ denote the completed layer assignment. We detect and resolve conflicts within and across layers using an LLM-based conflict detector:
\begin{equation}
(f_{\text{conf}}, E'_{\text{layers}}) = \text{LLM}(P_{\text{conflict}}(q, E_{\text{layers}})),
\end{equation}
where $f_{\text{conf}} \in \{0, 1\}$ indicates conflict presence, and $E'_{\text{layers}}$ is the pruned evidence chain.
After conflict resolution, we obtain the refined layered structure $E'_{\text{layers}}$, which we denote as $E'$ for brevity.
The prompt instructs the LLM to adjudicate conflicts by: (1) retaining documents with high relevance to the query and strong legal authority (indicated by authority cues such as statute hierarchy, court level, and jurisdiction when available); (2) removing redundant or contradictory documents; and (3) ensuring each required layer retains at least one representative document to preserve structural completeness.
These rules reduce redundancy and direct contradictions while preserving structural coverage.
The output is an ordered, layered evidence chain $E' = \langle E'_{\text{Def}}, E'_{\text{Cond}}, E'_{\text{Excp}}, E'_{\text{Case}}, E'_{\text{Rel}} \rangle$, which is passed as $E^*$ to the complex workflow's step-wise verification and answer reconstruction stages.
By structuring evidence along the logical progression of legal reasoning, the module allows the downstream workflow to cross-check candidate reasoning steps against distinct epistemic roles.

\noindent\textbf{Evidence-Quality Upper Bound.}
For a query $q$ with ground-truth answer $a^{\star}(q)$, let the retriever return a top-$k$ evidence set $E$.
Let $\mathsf{Good}(q,E)\in\{0,1\}$ denote a binary set-level quality predicate (e.g., passing coherence and coverage thresholds and additional sufficiency and consistency checks), and let $p \triangleq \Pr(\mathsf{Good}(q,E)=1)$ denote the prevalence of high-quality evidence sets.
For any evidence-grounded answerer $h$ that outputs $\hat{a}=h(q,E)$, define the correctness indicator $Y_h=\indic{\hat{a}=a^{\star}(q)}$ and the overall accuracy $\mathrm{Acc}(h)=\mathbb{E}[Y_h]$.

\begin{theorem}[Evidence-Quality Upper Bound]
\label{thm:evidence_ub}
Let
\begin{equation}
\beta \triangleq \sup_{h}\Pr\!\left(Y_h=1 \mid \mathsf{Good}(q,E)=0\right)
\end{equation}
be the best achievable accuracy on low-quality evidence sets under any evidence-grounded answerer $h$.
Then for any such answerer $h$,
\begin{equation}
\mathrm{Acc}(h)
\le \beta + (1-\beta)\,p.
\end{equation}
Moreover, if an evidence improvement procedure (e.g., repair) increases the prevalence of high-quality evidence sets from $p$ to $p'$ at fixed $\beta$, the upper bound $U(p)=\beta+(1-\beta)p$ changes by
\begin{equation}
\Delta U = U(p') - U(p) = (1-\beta)\,(p'-p) \le p'-p,
\end{equation}
which describes a change in the upper bound rather than an actual accuracy gain.
\end{theorem}

\newcommand{\evidencequalityproof}{%
\begin{proof}
We begin by formalizing the probabilistic setting. Let $(q,E)$ be drawn from a joint distribution over queries and evidence sets, and denote by 
\[
G := \mathsf{Good}(q,E) \in \{0,1\}
\]
the indicator of high-quality evidence. Define 
\[
p := \Pr(G=1).
\]
For any evidence-grounded answerer $h$, let $Y_h(q,E) \in \{0,1\}$ indicate the correctness of $h$ on the pair $(q,E)$. The overall accuracy of $h$ is then
\[
\mathrm{Acc}(h) = \Pr\!\bigl(Y_h(q,E)=1\bigr).
\]

\noindent\textbf{1. Upper bound for a fixed answerer.}
Applying the law of total probability,
\begin{equation*}
\begin{aligned}
\mathrm{Acc}(h)
&= \Pr(Y_h=1 \mid G=1)\Pr(G=1) \\
&\quad + \Pr(Y_h=1 \mid G=0)\Pr(G=0) \\
&= p\,\Pr(Y_h=1 \mid G=1) \\
&\quad + (1-p)\,\Pr(Y_h=1 \mid G=0).
\end{aligned}
\end{equation*}
The first conditional probability is trivially bounded by $1$. 
By definition of $\beta$,
\[
\Pr\!\bigl(Y_h=1 \mid G=0\bigr) \;\le\; \sup_{h'}\Pr\!\bigl(Y_{h'}=1 \mid G=0\bigr) \;=\; \beta .
\]
Substituting these two bounds yields
\[
\mathrm{Acc}(h) \;\le\; 1\cdot p \;+\; \beta\cdot(1-p) \;=\; \beta + (1-\beta)p .
\]

\noindent\textbf{2. Change in the upper bound under evidence improvement.}
Let $\mathrm{Acc}_{\text{pre}}(h)$ and $\mathrm{Acc}_{\text{post}}(h)$ denote the accuracy of a fixed answerer $h$ under the original and the improved evidence distributions, respectively.
Suppose the improvement raises the prevalence of high-quality evidence from $p$ to $p'$, while the inherent difficulty of low-quality evidence (quantified by $\beta = \sup_{h'}\Pr(Y_{h'}=1 \mid G=0)$) remains unchanged.  
Applying this bound to each regime yields, for every answerer $h$,
\[
\mathrm{Acc}_{\text{pre}}(h) \le \beta + (1-\beta)p, \qquad
\mathrm{Acc}_{\text{post}}(h) \le \beta + (1-\beta)p'.
\]
With $U(p)=\beta+(1-\beta)p$, the upper bound therefore changes by
\[
\Delta U = U(p') - U(p) = (1-\beta)(p'-p) \le p'-p,
\]
where the last inequality uses $\beta \in [0,1]$.
Since $\Delta U$ is a difference of two upper bounds, it characterizes how the attainable ceiling shifts with evidence quality; it does not by itself bound the difference $\mathrm{Acc}_{\text{post}}(h) - \mathrm{Acc}_{\text{pre}}(h)$ between actual accuracies.
\end{proof}
}

\section{Experiments}
\label{sec:experiments}
\subsection{Experimental Setup}

\begin{table*}[!t]
\centering
\small

\providecommand{\bestS}[1]{\multicolumn{1}{S}{\bfseries #1}}
\providecommand{\secondS}[1]{\multicolumn{1}{S}{\underline{#1}}}

\providecommand{\gain}[1]{(#1)}
\providecommand{\loss}[1]{(#1)}

\providecommand{\legendpatch}[2]{#2}

\sisetup{
  detect-weight=true,
  detect-family=true,
  table-number-alignment=center,
  round-mode=places,
  round-precision=2
}
\begin{tabular*}{\textwidth}{@{\extracolsep{\fill}}
  p{0.20\textwidth}
  S[table-format=2.2] @{\,} l
  S[table-format=2.2] @{\,} l
  S[table-format=1.2e1]
  S[table-format=2.2] @{\,} l
  S[table-format=2.2] @{\,} l
  S[table-format=1.2e1]
@{}}
\toprule
\multirow{2}{*}{\textbf{Method}} &
\multicolumn{5}{c}{\textbf{Bar Exam QA}} &
\multicolumn{5}{c}{\textbf{Housing Statute QA}} \\
\cmidrule(lr){2-6}\cmidrule(lr){7-11}
& \multicolumn{2}{c}{\textbf{Acc}} & \multicolumn{2}{c}{\textbf{F1-W}} & \textbf{Tokens}
& \multicolumn{2}{c}{\textbf{Acc}} & \multicolumn{2}{c}{\textbf{F1-W}} & \textbf{Tokens} \\
\midrule

DeepSeek-V3 (Baseline)
  & 62.18 &  & 62.11 &  & \secondS{\num{6.03e5}}
  & 52.23 &  & 51.93 &  & \secondS{\num{4.61e6}} \\

SELF-RAG
  & 45.06 & \loss{-17.12} & 45.37 & \loss{-16.74} & \num{1.25e6}
  & 41.34 & \loss{-10.89} & 40.86 & \loss{-11.07} & \num{9.89e6} \\

FLARE
  & 65.10 & \gain{+2.92} & 65.24 & \gain{+3.13} & \num{1.31e6}
  & \secondS{60.23} & \gain{+8.00} & \secondS{58.73} & \gain{+6.80} & \num{9.78e6} \\

RAG+
  & \secondS{66.78} & \gain{+4.60} & \secondS{66.76} & \gain{+4.65} & \num{9.83e5}
  & 57.09 & \gain{+4.86} & 58.07 & \gain{+6.14} & \num{6.85e6} \\

\midrule

\textbf{ALEX (Full)}
  & \bestS{75.73} & 
  & \bestS{75.73} & 
  & \num{1.49e6}
  & \bestS{65.72} & 
  & \bestS{66.40} & 
  & \num{1.09e7} \\

\textit{$\Delta$ vs. Best Baseline}
  & \textit{+8.95} &  & \textit{+8.97} &  & \textit{---}
  &  \textit{+5.49} &  & \textit{+7.67} &  & \textit{---} \\

\bottomrule
\end{tabular*}
\caption{Comparison of inference performance and computational cost against baseline models. Acc and F1-W denote accuracy and weighted F1 (\%), respectively, and token counts measure computational cost.
Bold marks the best performance, and underline marks the best baseline (lowest count for Tokens). Parentheses report differences relative to DeepSeek-V3 for Acc and F1-W.}
\label{tab:e2e_performance}
\end{table*}

\noindent{\textbf{Datasets.}}
We evaluate our framework on two benchmarks: Bar Exam QA and Housing Statute QA \cite{zheng2025reasoning}.
Bar Exam QA comprises 1,195 Multistate Bar Examination questions testing legal reasoning under exam-style scenarios, distributed as 37\% simple, 38\% medium, and 25\% complex questions.
Housing Statute QA includes 9,297 questions that are derived from statutory housing law across more than 50 U.S. jurisdictions and require precise interpretation of regulatory text, with 32\% simple, 31\% medium, and 37\% complex questions.
To enrich coverage, we augment the native corpora with 381 additional U.S. case PDFs from CourtListener and apply OCR to image-based files to ensure searchable text.
All compared methods share this augmented corpus.
We report accuracy and weighted F1 for end-to-end QA, along with classification accuracy for the complexity router.

\noindent{\textbf{Baselines.}}
We compare \Model~against a standard RAG baseline (DeepSeek-V3) and three representative RAG systems spanning adaptive and reasoning-oriented designs.
SELF-RAG \cite{asai2024selfrag} uses on-demand retrieval and self-reflection to regulate retrieval behavior and critique generated outputs.
FLARE \cite{jiang2023active} dynamically retrieves context based on model uncertainty during generation.
RAG+ \cite{wang2025rag+} targets reasoning-intensive legal settings through application-aware examples and structured contextual guidance.

\noindent{\textbf{Implementation Details.}}
We use DeepSeek-V3 for legal term identification and reasoning-score evaluation.
\Model, the standard RAG baseline, FLARE, and RAG+ all use DeepSeek-V3 as the generation backbone, whereas SELF-RAG uses its official Llama-2-13B checkpoint fine-tuned with reflection tokens.
The complexity score uses weights $w_1=0.4$, $w_2=0.2$, and $w_3=0.4$.
The seed set comprises 20\% of the data, 50\% is reserved for pseudo-labeling with $\tau=0.8$, and the remaining 30\% is held out for classifier evaluation; self-training runs for ten iterations.
For retrieval, BGE-M3 \cite{chen2024bge} embeddings are indexed in Chroma with HNSW \cite{malkov2018efficient}, the corpus is split into 1,000-token segments, and hybrid retrieval sets $\alpha=0.7$.
Evidence optimization sets $\delta_c=0.7$ and $\delta_v=0.6$, with at most $r=3$ completion rounds.
All experiments are conducted on an NVIDIA A800 GPU.

\subsection{Results and Analysis}

\noindent{\textbf{Overall Performance.}}
Table~\ref{tab:e2e_performance} summarizes end-to-end QA performance and token usage across both benchmarks.
\Model~outperforms all baselines in both accuracy and weighted F1.
On Bar Exam QA, \Model~achieves 75.73\% accuracy and 75.73\% weighted F1, and exceeds the strongest baseline (RAG+) by 8.95 and 8.97 percentage points, respectively.
On Housing Statute QA, \Model~attains 65.72\% accuracy and 66.40\% weighted F1, and exceeds the strongest baseline (FLARE) by 5.49 and 7.67 percentage points, respectively.
The strongest baseline shifts across datasets, whereas \Model~ranks first on both.
Compared with baselines that introduce dynamic behavior at isolated stages such as retrieval or generation, \Model~allocates reasoning depth according to query complexity and improves the structural coherence of the supporting evidence.
Table~\ref{tab:ablation_reformatted} isolates the contribution of each module.

\begin{table*}[!t]
\centering
\small

\providecommand{\bestS}[1]{\multicolumn{1}{S}{\bfseries #1}}
\providecommand{\secondS}[1]{\multicolumn{1}{S}{\underline{#1}}}

\providecommand{\gain}[1]{(#1)}
\providecommand{\loss}[1]{(#1)}

\sisetup{
  detect-weight=true,
  detect-family=true,
  table-number-alignment=center,
  round-mode=places,
  round-precision=2
}
\begin{tabular*}{\textwidth}{@{\extracolsep{\fill}}
  p{0.22\textwidth}
  c c c c
  S[table-format=2.2] @{\,} l
  S[table-format=2.2] @{\,} l
@{}}
\toprule
\multicolumn{1}{c}{\textbf{Model Configuration}} &
\textbf{Med. WF} &
\textbf{Cpx. WF} &
\textbf{Hybr. Ret.} &
\textbf{Evid. Opt.} &
\multicolumn{2}{c}{\textbf{Bar Exam Acc. (\%)}} &
\multicolumn{2}{c}{\textbf{Housing Acc. (\%)}} \\
\cmidrule(lr){6-7}\cmidrule(lr){8-9}
\midrule

\textbf{ALEX (Full)}
& \cmark & \cmark & \cmark & \cmark
& \bestS{75.73} & \gain{+4.52}
& \bestS{65.72} & \gain{+1.69} \\

ALEX-Base
& \cmark & \cmark & \cmark & \xmark
& \secondS{71.21} &
& \secondS{64.03} & \\

w/o Cpx. WF
& \cmark & \xmark & \cmark & \xmark
& 67.45 & \loss{-3.76}
& 60.14 & \loss{-3.89} \\

w/o Hybr. Ret.
& \cmark & \cmark & \xmark & \xmark
& 70.54 & \loss{-0.67}
& 63.76 & \loss{-0.27} \\

w/o Med. \& Cpx. WF
& \xmark & \xmark & \cmark & \xmark
& 62.18 & \loss{-9.03}
& 52.23 & \loss{-11.80} \\

\bottomrule
\end{tabular*}
\caption{Component ablation on legal QA benchmarks. Med./Cpx.\ WF denote medium/complex workflows; Hybr.\ Ret.\ and Evid.\ Opt.\ denote hybrid retrieval and evidence optimization (parentheses: $\Delta$ vs.\ underlined \Model-Base).}
\label{tab:ablation_reformatted}
\end{table*}

\begin{figure}[t]
    \centering
    \includegraphics[width=0.94\columnwidth]{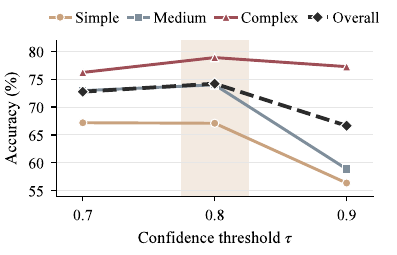}
    \caption{Classification accuracy (\%) per complexity tier and overall across pseudo-label thresholds $\tau$.}
    \label{fig:tau_classifier_accuracy}
\end{figure}

\begin{figure}[t]
    \centering
    \includegraphics[width=\columnwidth]{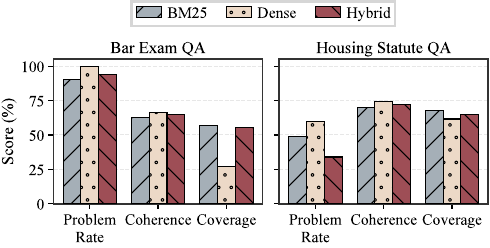}
    \caption{Evidence quality (\%) of BM25, dense, and hybrid on Bar Exam QA (left) and Housing Statute QA (right).}
    \label{fig:evidence_quality_diagnosis}
\end{figure}

\noindent{\textbf{Classifier Performance.}}
Routing quality depends on accurate complexity classification, because the predicted tier determines which workflow is activated for each query.
Figure~\ref{fig:tau_classifier_accuracy} shows that the classifier performs best at $\tau=0.8$, with an overall accuracy of 74.21\%.
Raising $\tau$ to 0.9 lowers accuracy from 67.10\% to 56.36\% on simple questions and from 74.00\% to 58.88\% on medium questions.
At $\tau=0.8$, accuracy on complex questions reaches 78.90\%, which matters most because these queries demand the deepest reasoning and are the most sensitive to routing errors.
The classifier is therefore well suited to directing the most demanding queries to the Verify-and-Reconstruct workflow.

\noindent{\textbf{Evidence Quality Diagnosis.}}
Prior legal RAG systems typically rank evidence by item-level relevance without enforcing set-level coherence or query coverage.
To examine this limitation, we vary the retriever (BM25, dense, and hybrid), evaluate top-$k$ evidence sets, and mark a set as problematic if $\text{coh}(E)<\delta_c$, $\text{cov}(q,E)<\delta_v$, or internal conflicts occur.
As shown in Figure~\ref{fig:evidence_quality_diagnosis}, problematic sets are prevalent across retrievers and benchmarks: problem rates reach 90.54--99.92\% on Bar Exam QA, where dense retrieval yields only 27.13\% coverage, and remain substantial on Housing Statute QA.
These findings indicate that item-level relevance alone is insufficient for legal reasoning when retrieved evidence is fragmented or inconsistent.

\noindent{\textbf{Efficiency.}}
In Table~\ref{tab:e2e_performance}, token counts sum all pipeline LLM input and output tokens, with reused calls counted once and offline pseudo-labeling excluded.
\Model~uses modestly more tokens than FLARE while raising accuracy by 10.63 and 5.49 percentage points; single-stage DeepSeek-V3 and RAG+ use fewer tokens, whereas \Model~gains 8.63--13.55 points over them.
To isolate routing from workflow capability, we run a supplementary comparison over shared workflow outputs with a seed-trained FLAN-T5-large router and frozen seed-fitted thresholds.
On 200 Housing Statute QA questions, this router reaches 63.5\% accuracy versus 62.0\% for always-Complex execution and cuts answer-model tokens by 57.3\% (95\% CI: 50.8--63.7\%).
On 200 Bar Exam QA questions, it achieves 71.0\% versus 71.5\% for direct LLM routing with 44.2\% fewer LLM tokens.
Overall, routing reserves multi-stage reasoning for demanding queries and cuts token cost relative to uniform Complex execution and direct LLM routing at comparable accuracy.

\noindent{\textbf{Impact of Pseudo-Labeling.}}
Confidence-driven pseudo-labeling stabilizes complexity learning under limited supervision.
Without it, overall classifier accuracy drops from 74.21\% to 59.89\%, and accuracy on medium-complexity questions falls from 74.00\% to 37.28\%.
This 36.72-point drop on the intermediate tier indicates that confidence-filtered pseudo-labels sharpen boundaries between adjacent tiers and improve routing reliability.

\noindent{\textbf{Impact of Core Components.}}
Table~\ref{tab:ablation_reformatted} reports component ablations relative to \Model-Base.
Disabling evidence optimization drops accuracy from 75.73\% to 71.21\% on Bar Exam QA and from 65.72\% to 64.03\% on Housing Statute QA; thus, set-level repair adds consistent gains beyond adaptive routing alone.
For example, on a Tennessee query in Housing Statute QA, initial retrieval met the coherence threshold but missed state-specific provisions.
Low coverage invoked LLM diagnosis, which triggered layered chain completion to retrieve the missing essential-services statute; step-wise verification and reconstruction then updated the citation from \S66-28-501 to \S66-28-502 and corrected the answer from NO to the reference YES.
Disabling supplementary retrieval while retaining all other stages left the answer at NO.
Removing the Complex workflow (w/o Cpx.\ WF) lowers accuracy to 67.45\% and 60.14\%.
Using only Direct Answering (w/o Med.\ \& Cpx.\ WF) further drops accuracy to 62.18\% and 52.23\%, which matches the standard DeepSeek-V3 baseline.
Finally, replacing hybrid retrieval with semantic-only retrieval (w/o Hybr.\ Ret.) reduces accuracy to 70.54\% and 63.76\%, as exact statutory terms and formulaic phrases benefit from lexical matching.

\section{Conclusion}
\label{sec:conclusion}
This paper presents \Model, a legal RAG framework that unifies complexity-aware workflow routing with coherence-driven evidence optimization.
\Model~routes queries to specialized workflows via a pseudo-labeled classifier and transforms fragmented evidence on complex queries into a five-layer reasoning chain through supplementation and pruning.
On both legal QA benchmarks, \Model~achieves consistent gains in accuracy and weighted F1 over strong baselines.

\section*{Acknowledgments}
This work was supported by the Zhejiang Provincial Laboratory of Philosophy and Social Sciences (No.~25SYS06ZD) and the Exploration Project of Zhejiang Provincial Natural Science Foundation (Grant No.~LMS26F020029).

\bibliography{references}


\end{document}